\documentclass[10pt,cameraready]{ieeeconf}

\usepackage{amsmath}
\usepackage{amssymb}
\usepackage{booktabs}
\usepackage{graphicx}
\usepackage{algorithm}
\usepackage{algpseudocode}
\usepackage[capitalize]{cleveref}
\usepackage{url}
\usepackage{float}
\hypersetup{hypertexnames=false}
\begin{document}

\title{BEP: Enforcing Energy Budgets for Individual Sessions\\in Adaptive Video Streaming}

\addauthor{Yikang Qiao}{1}
\addauthor{Haotian Su}{2}
\addauthor{Desen Zha}{2}
\addauthor{Jianye Zeng}{3}
\addauthor{Junchen Liu}{2}
\addauthor{Duan Huang}{1}
\thanks{Corresponding author: Duan Huang.}
\addaffiliation{1}{Central South University, Changsha, China}
\addaffiliationbreak{2}{University of Electronic Science and Technology of China, Chengdu, China}
\addaffiliationbreak{3}{University of Science and Technology of China, Hefei, China}

\hypersetup{
  pdftitle={BEP: Enforcing Energy Budgets for Individual Sessions in Adaptive Video Streaming},
  pdfauthor={Yikang Qiao, Haotian Su, Desen Zha, Jianye Zeng, Junchen Liu, Duan Huang},
  pdfkeywords={adaptive video streaming, energy budget, adaptive bitrate, quality of experience, BOLA}
}
\maketitle


\begin{abstract}
Delivering high quality of experience (QoE) within a limited energy budget is challenging for adaptive bitrate (ABR) streaming.
However, fixed energy weights cannot directly constrain individual session consumption under varying network conditions.
We propose Budget Enforcement via Projection (BEP), which preserves the BOLA bitrate proposal, estimates the energy required for the remaining video, and adaptively allocates surplus energy to constrain each bitrate decision.
Experiments on network traces demonstrate that BEP meets a 3.50\,Wh budget in 92.9\% of sessions, compared with 73.6\% for weighted BOLA, while achieving comparable QoE.
At a relative budget of 90\% of BOLA energy, BEP improves adherence from 96.3\% to 96.9\% and QoE from 1.556 to 1.584 over uniform allocation with a safety margin of 0.90.
Under the same relative budget, It achieves 96.6\% adherence on smartphone power model.
These results demonstrate the value of adaptive allocation for controlling energy consumption at the session level.
\end{abstract}
\begin{IEEEkeywords}
adaptive video streaming, energy budget, adaptive bitrate, quality of experience, BOLA
\end{IEEEkeywords}

\section{Introduction}
\label{sec:intro}
HTTP adaptive streaming delivers video under varying network conditions. Dynamic Adaptive Streaming over HTTP (DASH) defines the segment and representation formats \cite{dashstd}. The standard leaves adaptation decisions to the client \cite{stockhammer}. Early ABR algorithms estimate bandwidth from recent downloads \cite{liu}. Buffer based adaptation uses playable video to guide bitrate selection \cite{bba}. BOLA derives such a rule from Lyapunov optimization \cite{bola}. Model predictive control plans decisions over a short horizon \cite{mpc}. Pensieve learns adaptation policies through interaction with network environments \cite{pensieve}. Comyco uses imitation learning to account for perceptual quality \cite{comyco}. FESTIVE addresses stability and fairness among competing clients \cite{festive}. Oboe adjusts ABR parameters to changing network conditions \cite{oboe}. Real deployments also highlight the value of robust buffer based control \cite{puffer}. EAStream uses meta learning to adapt bitrate decisions to unseen network conditions \cite{eastream2026}. These approaches target QoE, while energy efficiency is increasingly emphasized in recent work \cite{timmerer2025review}.

\begin{figure}[!t]
\centering
\includegraphics[width=\columnwidth]{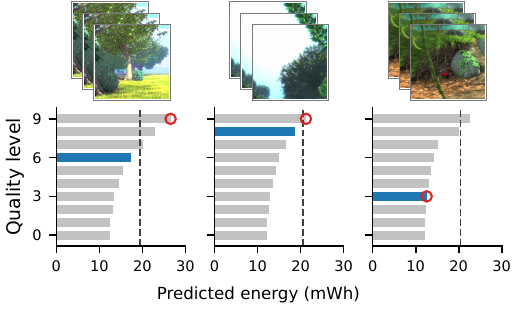}%
\caption{Three decisions recorded from the same SD-FS trace with BEP at a 90\% relative budget. The dashed line is the allowance, the circle marks the BOLA proposal, and the highlighted bar is the selected quality. Video frames are cropped from \emph{Big Buck Bunny} (\copyright~2008 Blender Foundation, \url{www.bigbuckbunny.org}, \href{https://creativecommons.org/licenses/by/3.0/}{CC BY 3.0}).}
\label{fig:concept}
\end{figure}

\begin{figure*}[!t]
\centering
\includegraphics[width=0.96\textwidth]{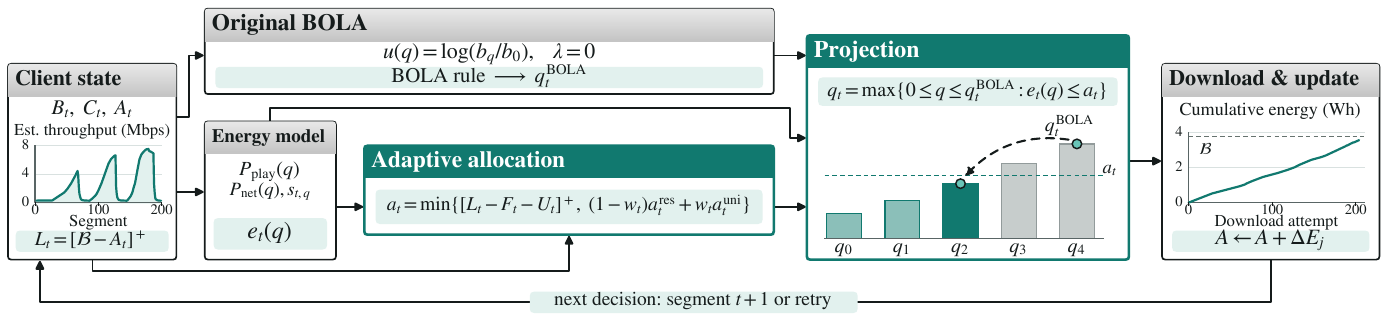}
\caption{Overview of BEP. Original BOLA proposes quality independently of energy control. Adaptive allocation blends reserve based and uniform allowances, with the balance shifting toward uniform allocation as surplus increases. Projection selects the highest feasible quality within the proposal, or the least costly candidate if none is feasible. Each download attempt updates energy and network statistics.}
\label{fig:mechanism}
\end{figure*}

Energy consumption introduces another resource constraint. Mobile streaming requires energy for data reception and video playback. Component power models characterize the energy costs of smartphone streaming \cite{yueenergy}. COCONUT provides power measurements across representations and device scenarios \cite{coconut}. SEED estimates energy use and emissions at segment granularity across provisioning and consumption \cite{seed2025}. Recent bitrate ladder design also accounts for device dependent decoding and enhancement costs \cite{premkumar2026}. Since transfer duration depends on the network, the same representation can incur different costs across sessions. A low mean consumption therefore need not satisfy a particular session's energy budget.

Existing energy aware ABR methods address different aspects of this problem. EnDASH adapts video downloads to cellular network dynamics \cite{endash}. GreenABR learns bitrate policies that account for energy and perceived quality \cite{greenabr}. ABUV jointly adapts bitrate and upsampling to bandwidth and energy costs \cite{abuv2025}. ESM incorporates perceptual quality and energy considerations into reinforcement learning for bitrate adaptation \cite{esm2026}. E-WISH incorporates energy into a weighted representation cost \cite{ewish}. A fixed weight trades quality against energy without explicitly tracking the remaining budget; in our comparison, W-BOLA ($\lambda=800$) consumes at most 90\% of BOLA energy on only 75.8\% of laptop traces. Proactive energy aware adaptation also integrates a user specified energy budget into app adaptation to meet a battery duration goal \cite{mengproactive}. Our focus is a known video's total session budget and the separation of the original ABR proposal from its enforcement. Projection provides a mechanism for restricting a decision to a feasible set \cite{boyd}. It is discrete and depends on the remaining energy and predicted representation costs.

We propose Budget Enforcement via Projection (BEP), which separates QoE optimization from energy budget control. BEP preserves BOLA bitrate proposal and estimates the energy required for the remaining video. By accounting for future energy requirements and network uncertainty, BEP adaptively determines the energy allowance for each segment. The proposed bitrate is then projected onto the set of representations permitted by the allowance. After each download attempt, the observed consumption updates the energy account, enabling subsequent decisions to adapt to the remaining budget.

We evaluate BEP on 326 network traces using laptop and smartphone power models. Under a 3.50\,Wh budget, BEP increases adherence from 73.6\% for weighted BOLA to 92.9\%, with similar QoE. To isolate the adaptive allocation, we compare BEP with an otherwise identical uniform allocation variant. At a 90\% relative budget, BEP improves both adherence and QoE over the uniform variant with a safety margin of 0.90. Our contributions are:
\begin{itemize}
\item We formulate energy budget control for individual video sessions and quantify the limitations of fixed energy weighting under varying network conditions.
\item We propose BEP, which combines adaptive allocation of the remaining energy with projection of the BOLA bitrate proposal.
\item We evaluate BEP under absolute and relative budgets on 326 traces, isolate the contributions of projection and allocation, and examine its applicability to two device power models.
\end{itemize}

\section{Method}
\label{sec:method}
\subsection{Problem formulation and energy accounting}
We consider a client receiving energy budget $\mathcal B$ before playback. A video has $N$ segments of duration $\tau$ and $K$ representations ordered by
bitrate $b_q$, $q=0,\ldots,K-1$. $s_{t,q}$ is the size of segment $t$ at
quality $q$ in kilobits. We evaluate the policy using the time average QoE score reported by Sabre
\cite{sabre}:
\begin{equation}
\mathrm{QoE}=\frac{\sum_{t=1}^{N}\log(b_{q_t^{\rm play}}/b_0)-g_p T_r/\tau}{T/\tau},
\label{eq:qoe}
\end{equation}
where $T$ is session time including rebuffering, $T_r$ is rebuffering time,
and $g_p=5$. Quality variations are reported separately by Sabre.
To restrict bitrate decisions, the client needs an estimate of energy costs. Given the current throughput estimate $C_t$ (kbps), the predicted energy of a segment is
\begin{equation}
e_t(q)=\frac{P_{\rm play}(q)\tau+P_{\rm net}(q)s_{t,q}/\max(C_t,1)}{3600},
\label{eq:energy}
\end{equation}
where $P_{\rm play}$ and $P_{\rm net}$ are the modeled playback and reception
powers in watts. For each transfer attempt $j$, let $q_j^{\rm dl}$ be its
quality, $d_j$ its transfer duration in seconds excluding time to first byte,
and $I_j$ indicate completion. With replacement disabled, the energy cost is
\begin{equation}
E=\frac{1}{3600}\sum_j[P_{\rm net}(q_j^{\rm dl})d_j+
I_jP_{\rm play}(q_j^{\rm dl})\tau].
\label{eq:realenergy}
\end{equation}
Abandoned transfers incur reception energy. Playback energy is assigned once
per completed segment.

We seek a policy $\pi$ that maximizes QoE subject to $E(\pi)\le\mathcal B$ for
each session. We report the fraction of sessions meeting the constraint
(budget adherence). For relative budgets, $\mathcal B=\beta E_{\rm BOLA}$,
where $E_{\rm BOLA}$ is obtained offline for each trace. The online BEP
controller receives only the budget value.

\subsection{Bitrate proposal}
BEP obtains a quality proposal from BOLA, which uses logarithmic quality utility $u(q)=\log(b_q/b_0)$ and buffer occupancy
$B_t$. Its buffer component selects
\begin{equation}
q_t^{\rm buf}=\arg\max_q\frac{V_p(u(q)+g_p)-B_t}{b_q}.
\end{equation}
Its full rule includes throughput adjustments and a download delay
\cite{bola}. BEP preserves this rule to obtain the proposal $q_t^{\rm BOLA}$.

To isolate the effect of energy weighting, we construct weighted BOLA (W-BOLA), using
\begin{equation}
\hat u_\lambda(q)=u(q)+\lambda(e_{\max}^{\rm ref}-e_q^{\rm ref}),
\label{eq:aug}
\end{equation}
where $e_q^{\rm ref}$ is a fixed reference cost computed with playback
duration $\tau$ and reference transfer duration
$0.5(q/(K-1)+0.2)$ seconds, and $e_{\max}^{\rm ref}=\max_q e_q^{\rm ref}$.
For $\lambda>0$, the utility table and $V_p$ are initialized from the weighted
utility, and the basic BOLA mode is used.
\begin{figure}[!t]
\centering
\includegraphics[width=\columnwidth]{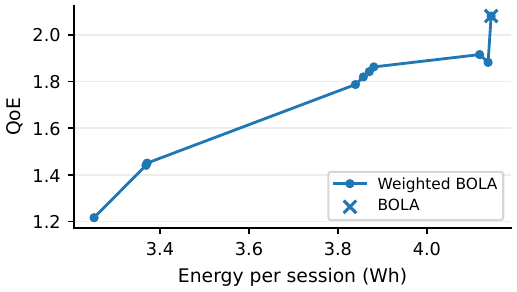}%
\caption{Mean energy consumption and QoE on 10 SD-FS traces. The markers are connected
in ascending order of the energy weight
$\lambda \in \{0,50,100,150,250,400,600,800,1000,1500\}$.}
\label{fig:frontier}
\end{figure}

\begin{table*}[!t]
\centering
\caption{Absolute budgets on 326 laptop traces. Energy and QoE are session means. Baseline adherence is evaluated after playback.}
\label{tab:main}
\setlength{\tabcolsep}{5pt}
\begin{tabular*}{\textwidth}{@{\extracolsep{\fill}}lcccccc@{}}
\toprule
Method & Energy (Wh) & Wh/min & QoE & Adh. @4.00 Wh & Adh. @3.50 Wh & Adh. @3.00 Wh \\
\midrule
BOLA & 4.016 & 0.404 & 2.091 & 44.2\% & 10.1\% & 0.0\% \\
Dynamic & 4.010 & 0.403 & 2.066 & 44.2\% & 9.5\% & 0.0\% \\
Throughput & 3.819 & 0.384 & 1.817 & 90.8\% & 9.8\% & 0.0\% \\
W-BOLA (400) & 3.793 & 0.381 & 1.934 & 71.5\% & 39.9\% & 8.6\% \\
W-BOLA (800) & 3.485 & 0.350 & 1.532 & 75.2\% & 73.6\% & 12.3\% \\
Reinforcement learning & 5.818 & 0.585 & 0.860 & 30.7\% & 9.5\% & 0.0\% \\
\midrule
BEP-Uniform, 4.00 Wh & 3.750 & 0.377 & 1.886 & 95.4\% & --- & --- \\
BEP, 4.00 Wh & 3.718 & 0.374 & 1.839 & \textbf{96.3}\% & --- & --- \\
BEP-Uniform, 3.50 Wh & 3.467 & 0.348 & 1.591 & --- & 92.6\% & --- \\
BEP, 3.50 Wh & 3.443 & 0.346 & 1.525 & --- & \textbf{92.9}\% & --- \\
BEP-Uniform, 3.00 Wh & 3.100 & 0.312 & 1.054 & --- & --- & 67.5\% \\
BEP, 3.00 Wh & 3.092 & 0.311 & 0.995 & --- & --- & \textbf{72.1}\% \\
\bottomrule
\end{tabular*}
\end{table*}

\subsection{Adaptive energy allocation}
Let $A_t$ denote energy accounted for before the decision at segment $t$,
$L_t=[\mathcal B-A_t]^+$ the available energy, and $R_t=N-t+1$ the number of
remaining segments. Here $[x]^+=\max(x,0)$.
A uniform allocation sets $a_t^{\rm uni}=\eta L_t/R_t$, where $\eta\in(0,1]$ controls the safety margin. To account for future playback and reception costs, BEP forecasts future energy
using the observed inverse throughput $X_j=d_j/s_j^{\rm dl}$, where
$s_j^{\rm dl}$ is the actual transferred amount in kilobits. It maintains
the mean $\mu_t$ and sample standard deviation $\sigma_t$ of completed
transfers, an exponential moving average $m_t$ of all transfer observations,
and an exponential moving average $D_t$ of the absolute deviation from
$m_t$ on completed transfers. The moving averages use coefficient 0.15. Updates use observations with positive transferred size and duration. The deviation is evaluated after updating $m_t$.
Before observations are available, the inverse of the current throughput
estimate initializes the forecast and the deviation is zero.

Because reception energy is proportional to inverse throughput, we use these statistics to estimate the cost of future transfers. Define $x_t=\max(\mu_t,m_t)$ and $z_t=\max(\sigma_t,D_t)$.
With $H_t=\sum_{i=t+1}^N s_{i,0}$, the estimated future base energy and
uncertainty reserve are
\begin{equation}
\begin{split}
F_t&=\frac{(R_t-1)P_{\rm play}(0)\tau+P_{\rm net}(0)H_t x_t}{3600},\\
U_t&=\frac{P_{\rm net}(0)H_t(\epsilon x_t+kz_t)}{3600}.
\end{split}
\label{eq:reserve}
\end{equation}
$F_t$ estimates the future playback and reception energy at quality zero, while $U_t$ accounts for network uncertainty.

reserve is $S_t=[L_t-F_t-U_t-e_t(0)]^+$. BEP computes
\begin{equation}
\begin{aligned}
w_t&=\frac{S_t}{\max(S_t+c(F_t+e_t(0))+2U_t,\delta)},\\
\alpha_t&=\alpha_{\min}+(1-\alpha_{\min})w_t.
\end{aligned}
\label{eq:weight}
\end{equation}
where $\delta=10^{-12}$ prevents division by zero.
The reserve based allowance distributes surplus across the remaining segments:
\begin{equation}
a_t^{\rm res}=\min\{[L_t-F_t-U_t]^+,e_t(0)+\alpha_t S_t/R_t\}.
\end{equation}
BEP blends the two allocation rules:
\begin{equation}
a_t=\min\{[L_t-F_t-U_t]^+,
(1-w_t)a_t^{\rm res}+w_t a_t^{\rm uni}\}.
\label{eq:pace}
\end{equation}
When surplus is small or network uncertainty is high, $w_t$ decreases, giving greater weight to reserve based allocation. As surplus increases relative to the base cost and uncertainty, the allocation approaches uniform pacing. The outer bound retains the estimated future energy reserve. The coefficient $\alpha_{\min}$ controls the surplus released when $w_t$ is small, while $c$ determines how rapidly the allocation changes with surplus.

\subsection{Projection and feedback}
The allowance determines which representations can be selected at the current decision. For a proposal $q_t^{\rm BOLA}$, define the feasible set
$\mathcal F_t=\{q:0\le q\le q_t^{\rm BOLA},\,e_t(q)\le a_t\}$.
BEP selects
\begin{equation}
q_t=\begin{cases}
\max\mathcal F_t,&\mathcal F_t\ne\varnothing,\\
\arg\min_{0\le q\le q_t^{\rm BOLA}}e_t(q),&\text{otherwise}.
\end{cases}
\label{eq:proj}
\end{equation}
The first case preserves the proposal if it is feasible and otherwise selects the highest feasible quality. If the set is empty, the second case limits the predicted cost of the current transfer. Scanning all candidates accommodates nonmonotonic costs across quality levels.
BEP retains the BOLA delay and updates its last quality state. After each download attempt, the cumulative energy
consumption is updated according to \eqref{eq:realenergy},
based on the observed transfer duration and completion status. The controller also
updates the throughput statistics. The first download at the default
startup quality is included in the account; abandoned downloads trigger
projection of the retry proposal using the updated account.
\begin{algorithm}[t]
\caption{BEP at segment $t$}
\label{alg:bep}
\begin{algorithmic}[1]
\State Obtain BOLA proposal $q$ and throughput estimate $C_t$
\State Compute costs $e_t(q')$ by \eqref{eq:energy}
\State Estimate $F_t,U_t$ using \eqref{eq:reserve}
\State Compute $w_t,\alpha_t$ and allowance by \eqref{eq:weight}, \eqref{eq:pace}
\State Select quality using \eqref{eq:proj}; retain BOLA delay
\State Download and update account and throughput statistics
\State If abandoned, project the retry proposal
\end{algorithmic}
\end{algorithm}
If each attempt fits the available energy, the account remains within the budget by induction. Actual costs can differ from forecasts, and even the cheapest candidate can exceed the allowance. Hence adherence is evaluated empirically. The segment sizes are assumed available from the video metadata. The
lowest representation's suffix sizes are precomputed in $O(N)$ time.
Running statistics require constant work per observation, and projection
requires $O(K)$ time per decision.

\section{Experiments}
\label{sec:exp}
\begin{table}[!t]
\centering
\caption{Adherence (percent) at 3.50 Wh by network family; QoE is for BEP; Uni. denotes BEP-Uniform.}
\label{tab:family}
\setlength{\tabcolsep}{2.7pt}
\begin{tabular*}{\columnwidth}{@{\extracolsep{\fill}}lccccccc@{}}
\toprule
Family & N & BOLA & WB400 & WB800 & Uni. & BEP (QoE) \\
\midrule
SD-FS & 100 & 0.0 & 0.0 & 99.0 & 100.0 & 100.0 (1.290) \\
HD-FS & 100 & 0.0 & 91.0 & 100.0 & 100.0 & 100.0 (2.209) \\
4G & 40 & 82.5 & 97.5 & 100.0 & 100.0 & 100.0 (3.128) \\
3G & 86 & 0.0 & 0.0 & 1.2 & 72.1 & 73.3 (0.259) \\
\bottomrule
\end{tabular*}
\end{table}

\subsection{Setup}

We use Sabre \cite{sabre} with the TOMM19 movie manifest and 326 distinct
network traces: 100 SD-FS, 100 HD-FS, 86 3G, and 40 4G. The video has 199
segments of 3\,s each, with 10 bitrates from 230 to 6000\,kbps
and a 25\,s buffer. Power parameters are derived from COCONUT \cite{coconut}
current measurements for x264 and 1\,s segments, with assumed supply voltages
of 19\,V (laptop) and 3.85\,V (smartphone). We interpolate 12 measured
levels to the 10 simulation levels by normalized index. All policies use the same power profiles. Before interpolation, laptop playback and reception powers span 14.0--16.9 W and 11.6--12.8 W, respectively; the smartphone ranges are approximately 1.1--1.5 W and 1.0--1.3 W.

We compare BOLA, Dynamic, Throughput, weighted BOLA, and an A2C policy. W-BOLA uses fixed weights 400 and 800. The A2C policy is initialized by behavior cloning from BOLA and trained using QoE as its reward. BEP uses $\eta=0.95$, $\alpha_{\min}=0.45$, $c=0.10$, $\epsilon=0.05$, and $k=0.5$. Settings were selected during exploratory experiments on 80 traces from the same collection. Supplementary material also reports results on the other 246 traces. BEP-Uniform uses the same cost prediction, fallback, proposal and accounting as BEP, with $a_t=a_t^{\rm uni}$.

\begin{figure}[!t]
\centering
\includegraphics[width=0.94\columnwidth]{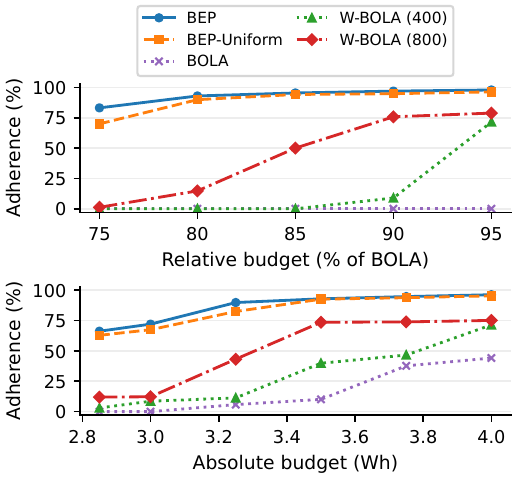}
\caption{Budget adherence across relative and absolute budgets.}
\label{fig:budget}
\end{figure}

\begin{figure}[!t]
\centering
\includegraphics[width=0.94\columnwidth]{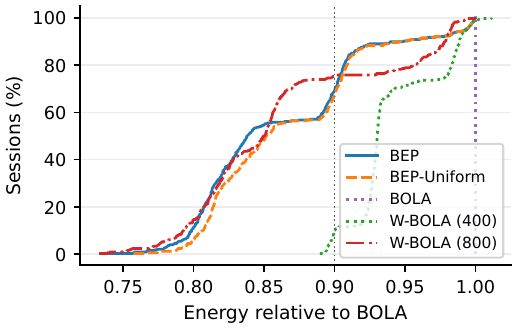}
\caption{Energy relative to BOLA over 326 traces at a fixed 3.50\,Wh budget. The dotted line marks a ratio of 0.90.}
\label{fig:cdf}
\end{figure}

\subsection{Session budget adherence}
\Cref{tab:main} compares BEP with conventional and energy weighted policies under absolute budgets. At 3.50\,Wh, BEP achieves
92.9\% adherence with QoE 1.525 and mean energy 3.443\,Wh, compared
with 73.6\%, 1.532 and 3.485\,Wh for W-BOLA (800).
At the strict 3.00\,Wh budget, BEP improves adherence from 67.5\% for
BEP-Uniform to 72.1\%, with a lower QoE.

Budget adherence measures the frequency of budget violations, while the mean budget overrun quantifies their overall magnitude. At a budget of 3.50 Wh, the mean overrun across all sessions is 0.543 Wh for BOLA and 0.240 Wh for W-BOLA (\(\lambda=800\)), compared with 0.068 Wh for BEP. At 3.00 Wh, BEP reduces the mean overrun by 79.9\% compared with W-BOLA (\(\lambda=800\)). These results further demonstrate the effectiveness of explicit session energy control.

\Cref{fig:budget} shows adherence across absolute and relative budgets. At 3.50\,Wh, BEP meets the budget on all SD-FS, HD-FS and 4G traces, and on 73.3\% of 3G traces (\Cref{tab:family}). Longer transfers make tight budgets difficult on 3G: even fixed quality zero playback consumes 3.303\,Wh on average and meets the 3.00\,Wh budget in only 38.4\% of sessions.

\begin{figure}[!t]
\centering
\includegraphics[width=0.94\columnwidth]{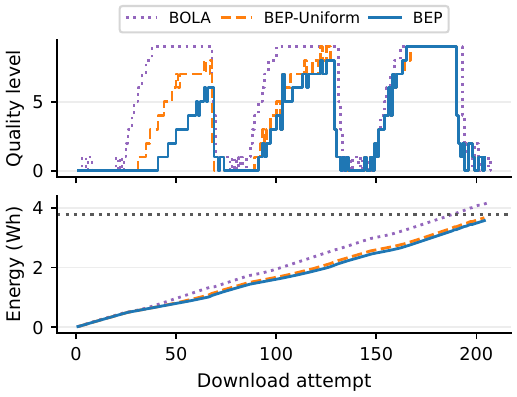}
\caption{Quality and cumulative energy on SD-FS trace.}
\label{fig:trace}
\end{figure}

\begin{table}[!t]
\centering
\caption{Relative budget sweep on the laptop model. Uniform denotes BEP-Uniform. Clip rate includes retry decisions.}
\label{tab:sweep}
\setlength{\tabcolsep}{2.5pt}
\begin{tabular*}{\columnwidth}{@{\extracolsep{\fill}}llcccc@{}}
\toprule
Budget & Method & Adh. (\%) & QoE & Wh & Clip (\%) \\
\midrule
95\% & Uniform & 96.3 & 1.787 & 3.678 & 58.4 \\
 & BEP & 97.9 & 1.735 & 3.642 & 60.2 \\
90\% & Uniform & 94.8 & 1.646 & 3.547 & 70.1 \\
 & BEP & 96.9 & 1.584 & 3.513 & 70.9 \\
85\% & Uniform & 94.2 & 1.458 & 3.399 & 79.8 \\
 & BEP & 95.4 & 1.385 & 3.369 & 79.9 \\
80\% & Uniform & 89.9 & 1.186 & 3.233 & 87.8 \\
 & BEP & 92.9 & 1.116 & 3.213 & 86.8 \\
75\% & Uniform & 69.9 & 0.778 & 3.057 & 93.7 \\
 & BEP & 83.1 & 0.717 & 3.043 & 93.1 \\
\bottomrule
\end{tabular*}
\end{table}

\Cref{fig:cdf} shows the distribution of energy relative to BOLA under a fixed 3.50\,Wh budget. The median ratio is 0.838 for BEP
and 0.851 for BEP-Uniform. The fraction of sessions consuming at most 90\% of their BOLA energy is 69.0\% and 67.2\%, respectively.
W-BOLA (800) attains 75.8\% at this ratio threshold. The ranking here differs from the absolute budget comparison because the denominator varies across traces. When the controller instead receives a 90\% relative budget as input, BEP achieves 96.9\% adherence.

To illustrate how these aggregate differences arise during playback, \Cref{fig:trace} shows individual decisions on one SD-FS trace.
At a budget of 3.773\,Wh, BOLA consumes 4.192\,Wh, BEP-Uniform
3.667\,Wh, and BEP 3.572\,Wh. Both projection policies satisfy
the budget on this trace. BEP consumes less energy and obtains lower QoE (1.103 versus 1.327 for BEP-Uniform), illustrating the trade-off between reservation and quality on this example.

\suppressfloats[t]
\begin{table}[t]
\centering
\caption{Projection and utility weighting at 3.50\,Wh. All projection variants use adaptive allocation.}
\label{tab:projection_ablation}
\setlength{\tabcolsep}{1.4pt}
\begin{tabular*}{\columnwidth}{@{\extracolsep{\fill}}lccccc@{}}
\toprule
Proposal / method & $\lambda$ & Projection & \shortstack{Adh.\\(\%)} & QoE & \shortstack{Energy\\(Wh)} \\
\midrule
BOLA & 0 & No & 10.1 & 2.091 & 4.016 \\
W-BOLA (400) & 400 & No & 39.9 & 1.934 & 3.793 \\
W-BOLA (800) & 800 & No & 73.6 & 1.532 & 3.485 \\
\midrule
W-BOLA (400) + BEP & 400 & Yes & 93.3 & 1.446 & 3.337 \\
W-BOLA (800) + BEP & 800 & Yes & 93.3 & 1.213 & 3.178 \\
BEP & 0 & Yes & 92.9 & 1.525 & 3.443 \\
\bottomrule
\end{tabular*}
\end{table}

\begin{table}[t]
\centering
\caption{Allocation ablation with identical segment cost prediction and fallback. Full margin scans are in Supplementary Sec. A.}
\label{tab:allocation}
\setlength{\tabcolsep}{4pt}
\begin{tabular*}{\columnwidth}{@{\extracolsep{\fill}}llcc@{}}
\toprule
Budget & Method & Adh. (\%) & QoE \\
\midrule
3.00 Wh & Uniform ($\eta=.90$) & 71.2 & 0.948 \\
 & BEP & 72.1 & 0.995 \\
90\% rel. & Uniform ($\eta=.90$) & 96.3 & 1.556 \\
 & BEP & 96.9 & 1.584 \\
\bottomrule
\end{tabular*}
\end{table}

\begin{figure}[t]
\centering
\includegraphics[width=0.94\columnwidth]{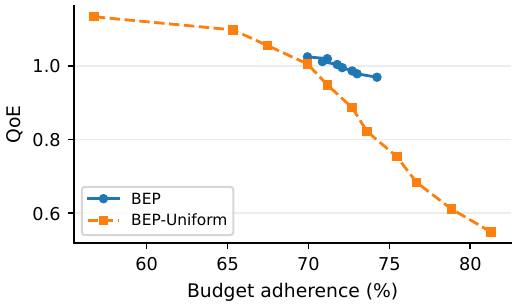}
\caption{QoE and budget adherence at 3.00\,Wh.
BEP varies $\alpha_{\min}$ from 0 to 1 across
eight settings, while BEP-Uniform varies $\eta$
from 0.75 to 1.00 in steps of 0.025.}
\label{fig:allocation_frontier}
\end{figure}

\subsection{Behavior under varying budgets}
As the relative budget decreases from 95\% to 75\%, the fraction of decisions changed by projection (including retries) increases from 60.2\% to 93.1\% for BEP, while QoE decreases from 1.735 to 0.717 (\Cref{tab:sweep} and Supplementary Fig.~S3). At the 75\% budget, BEP improves adherence from 69.9\% to 83.1\% over BEP-Uniform despite similar clip rates. Adaptive allocation therefore influences both the frequency and outcome of projection. Fixed quality zero playback consumes 2.773\,Wh on average, providing an
empirical reference for the cost of completing playback.

\subsection{Ablation and sensitivity}

\paragraph{Utility weighting.}
\Cref{tab:projection_ablation} compares the original and weighted BOLA proposals
with and without the adaptive projection. At 3.50\,Wh, adding projection raises adherence from 39.9\% to
93.3\% at $\lambda=400$ and from 73.6\% to 93.3\% at $\lambda=800$.
Among the projected policies, the original BOLA proposal achieves the
highest QoE (1.525), with adherence within 0.4 percentage points of the
weighted proposals. Energy weighting therefore offers little additional
adherence in this setting while limiting the quality of the proposal.
This supports separating budget control from the original QoE utility.

\paragraph{Budget allocation.}
To isolate the effect of adaptive allocation, \Cref{tab:allocation} compares BEP with BEP-Uniform at $\eta=0.90$. At 3.00\,Wh, BEP increases adherence from 71.2\% to 72.1\% and QoE from 0.948 to 0.995. At a 90\% relative budget, adherence increases from 96.3\% to 96.9\% and QoE from 1.556 to 1.584. On the 246 traces outside the tuning subset, the 3.00\,Wh QoE gain is 0.0477 (paired bootstrap 95\% interval $[0.0407,0.0542]$) at the same adherence.

\Cref{fig:allocation_frontier} compares the QoE and adherence of BEP and BEP-Uniform under different parameter settings at 3.00\,Wh, with relative budget results reported in Supplementary Sec.~A. At BEP's default adherence levels, the highest mean QoE obtainable by mixing the sampled BEP-Uniform settings across sessions is 0.918 at 3.00\,Wh and 1.451 at the 90\% relative budget, compared with
0.995 and 1.584 for BEP, respectively. Across the evaluated values of $\alpha_{\min}$, BEP maintains QoE between 0.969 and 1.024 and
adherence between 69.9\% and 74.2\% at 3.00\,Wh. These results indicate that adaptive allocation achieves a favorable and consistent QoE and adherence trade-off across the evaluated parameters.

\begin{table}[!t]
\centering
\caption{Device power models, 90\% relative budget, 326 traces.}
\label{tab:devices}
\setlength{\tabcolsep}{3pt}
\begin{tabular*}{\columnwidth}{@{\extracolsep{\fill}}llccc@{}}
\toprule
Device & Method & Wh & QoE & Adh. (\%) \\
\midrule
Laptop & BOLA & 4.016 & 2.091 & 0.0 \\
 & WB800 & 3.485 & 1.532 & 75.8 \\
 & BEP-Uniform & 3.547 & 1.646 & 94.8 \\
 & BEP & 3.513 & 1.584 & 96.9 \\
\midrule
Phone & BOLA & 0.371 & 2.091 & 0.0 \\
 & WB800 & 0.338 & 1.961 & 66.3 \\
 & BEP-Uniform & 0.325 & 1.750 & 95.7 \\
 & BEP & 0.322 & 1.705 & 96.6 \\
\bottomrule
\end{tabular*}
\end{table}

Increasing $\alpha_{\min}$ generally improves QoE at the expense of adherence (Supplementary Sec.~B). At a 90\% relative budget, adherence remains at 96.9\% as $\alpha_{\min}$ increases from 0 to 0.45, while QoE rises from 1.559 to 1.584. We use 0.45 as an intermediate setting across the two scenarios.

\paragraph{Feedback control.}
At a 90\% relative budget, the PI controller attains 83.7\% adherence and QoE 1.519, compared with 96.9\% and 1.584 for BEP under the same energy accounting. The simultaneous gains in adherence and QoE suggest that anticipating future energy costs can complement feedback based budget control.

\subsection{Device power characteristics}

At a 90\% relative budget, BEP achieves 96.9\% and 96.6\% adherence on the laptop and smartphone models, respectively (\Cref{tab:devices}), improving upon W-BOLA ($\lambda=800$) by 21.1 and 30.3 percentage points. With the same parameter settings, BEP maintains adherenceof at least 95.4\% on both models across relative budgets from 85\% to 95\% (Supplementary Sec.~C).

\section{Conclusion}
In this paper, we proposed BEP, an energy aware bitrate adaptation framework that controls energy consumption within individual streaming sessions. BEP adaptively allocates the remaining energy budget and constrains bitrate decisions through projection. Experiments on network traces demonstrate that BEP achieves higher budget adherence while maintaining comparable QoE. The same configuration is effective on laptop and smartphone power models. Future work will validate the model on physical devices and improve performance under diverse conditions.

\bibliographystyle{IEEEtran}
\bibliography{references}
\end{document}